\pdfoutput=1
\documentclass{article}

\PassOptionsToPackage{numbers, compress}{natbib}
\usepackage[main, final]{neurips_2026}

\usepackage[utf8]{inputenc} 
\usepackage[T1]{fontenc}    
\usepackage{hyperref}       
\usepackage{url}            
\usepackage{booktabs}       
\usepackage{amsfonts}       
\usepackage{nicefrac}       
\usepackage{microtype}      
\usepackage{xcolor}         
\usepackage{amsmath}
\usepackage{graphicx}
\usepackage{multirow}
\usepackage{subcaption}
\usepackage{wrapfig}
\usepackage{algorithm}
\usepackage{algpseudocode}

\title{Spatial-temporal Attributes Enhanced Prompt Weighting and Fusion for Video Recognition}

\author{%
  Weilin Qiu$^{1}$ \quad
  Kaiyan Cao$^{1}$ \quad
  Andy Jin-Hua Ma$^{1,2,3}$\thanks{Corresponding author.} \\[1ex]
  $^{1}$Sun Yat-sen University, China \\
  $^{2}$Guangdong Provincial Key Laboratory of Information Security Technology, China \\
  $^{3}$Key Laboratory of Machine Intelligence and Advanced Computing, Ministry of Education, China \\[0.5ex]
  \texttt{\{qiuwlin5, caoky3\}@mail2.sysu.edu.cn}, \texttt{majh8@mail.sysu.edu.cn}
}

\begin{document}

\maketitle
\begin{abstract}
Adapting large-scale vision-language models (VLMs) such as CLIP to video understanding has drawn increasing attention.
Prompt tuning offers an efficient and promising way to adapt VLMs to this task.
While existing methods propose to enrich textual information over simple textual templates via large language models (LLMs), the generated descriptions are often coarse and may lead to semantic misalignment with the specific video.
To address this issue, we propose \textbf{S}patial-\textbf{T}emporal \textbf{A}ttributes enhanced prompt \textbf{W}eighting and \textbf{F}usion (ST-AWF), a novel parameter-efficient fine-tuning framework for various video recognition tasks.
In our method, LLM is leveraged to generate spatial and temporal attributes for each action category, enriching text prompts with informative descriptions. 
To mitigate attribute irrelevance in LLM outputs, we design a vision-guided prompt weighting mechanism that dynamically evaluates the relevance of each attribute embedding based on its similarity to video features, thereby emphasizing discriminative cues.
Furthermore, a dual-attention cross-modal fusion module is proposed to align weighted textual prompts of spatial--temporal attributes with video features for fine-grained cross-modal feature enhancement.
Extensive experiments demonstrate that ST-AWF achieves state-of-the-art performance on multiple video recognition benchmarks, consistently improving both discriminability and generalization ability to unseen classes, while maintaining high efficiency with a small number of trainable parameters.
Code is available at \url{https://github.com/QiuWilliam/ST-AWF.git}.
\end{abstract}

\section{Introduction}

Pretrained on massive image-text datasets, vision-language models (VLMs), such as CLIP~\cite{radford2021learning}, ALIGN~\cite{jia2021scaling}, and BLIP-2~\cite{li2023blip}, demonstrate strong generalization ability.
They have been successfully deployed in a range of image-based downstream tasks, including image captioning~\cite{nguyen2023improving}, few-shot learning~\cite{huang2024lp++,tang2024amu,wang2024clip}, and image retrieval~\cite{chen2020uniter,luo2022clip4clip}.
Building on the success in image-based applications, recent efforts have increasingly focused on transferring the powerful cross-modal representation capabilities to video understanding~\cite{huang2024froster,rasheed2023fine,wang2021actionclip,weng2023open,xu2021videoclip}.

To bridge the modality gap between images and videos~\cite{li2024multimodal}, many existing studies adopt full-parameter fine-tuning for adapting CLIP to video tasks~\cite{ni2022expanding,pan2022st,yang2023aim}.
Temporal modeling through cross-frame interactions~\cite{weng2023open} or temporal attention~\cite{kim2024leveraging} has been proposed to capture temporal variations in videos.
To preserve the generalization ability aligned with the original CLIP model, researchers have designed regularization strategies such as weight ensembling~\cite{chen2024ost,kim2024leveraging,wang2024vilt,weng2023open} and knowledge distillation~\cite{huang2024froster}. Nevertheless, full-parameter fine-tuning is computationally expensive. Moreover, it may overwrite the general knowledge acquired during CLIP pre-training, thereby increasing the risk of overfitting to task-specific data.

\begin{figure}[t]  
    \centering
\includegraphics[width=0.96\textwidth]{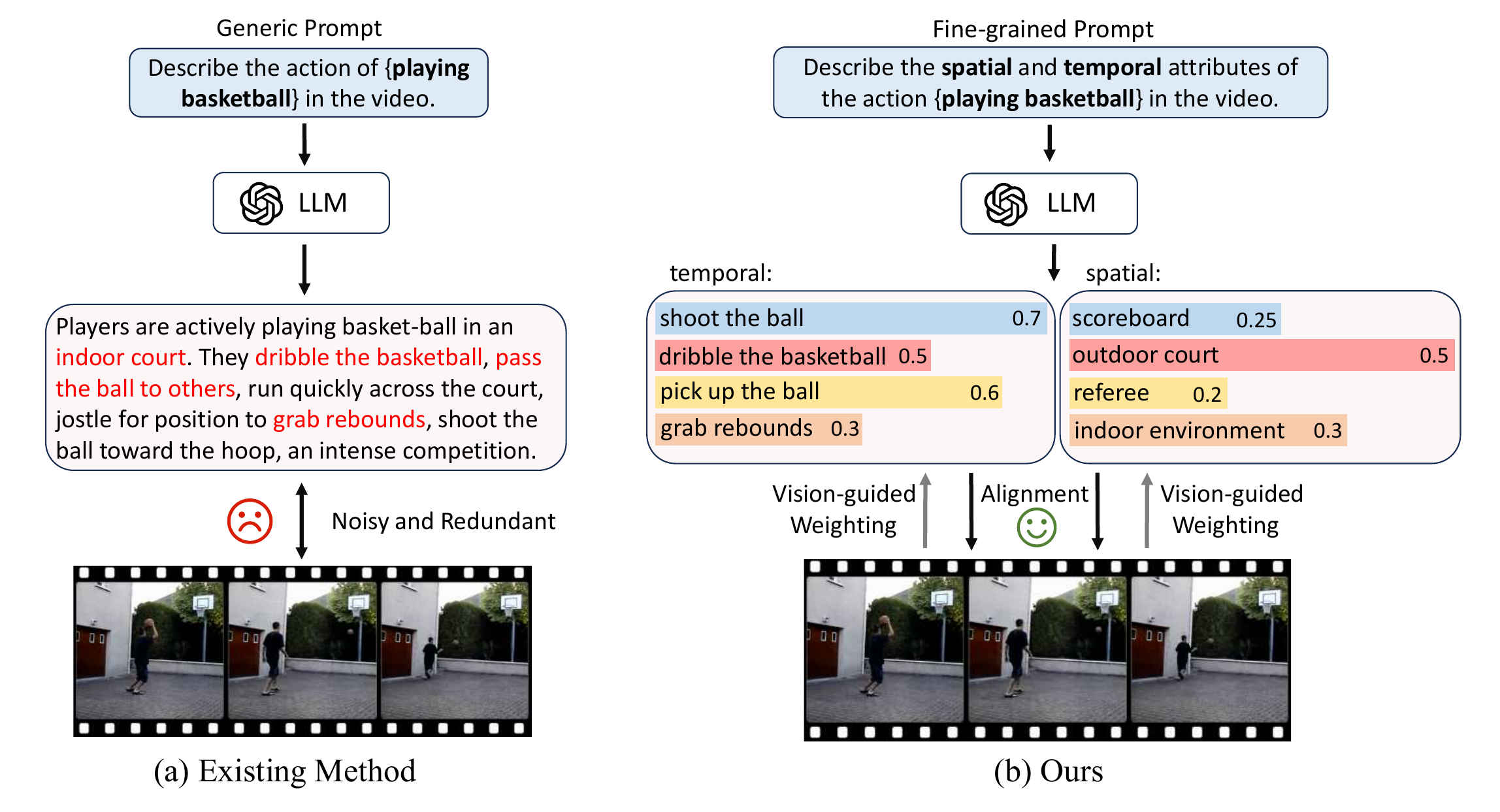}
    \caption{Motivation of this work. (a) Unprocessed outputs introduce noisy and redundant descriptions, resulting in semantic misalignment. (b) We propose to generate spatial and temporal attributes for each action class. Then, these attribute prompts are adaptively weighted according to visual features, suppressing irrelevant attributes w.r.t. each specific video for more accurate alignment.
    }
    \label{fig:intro}
\end{figure}

In contrast to full-parameter fine-tuning, an alternative approach is parameter-efficient fine-tuning (PEFT). Representative methods such as prompt tuning~\cite{rasheed2023fine,wang2024vilt,wang2026learning} and adapter tuning~\cite{ahmad2025t2l,wang2024multimodal} achieve fast task adaptation while preserving the original representation capacity of CLIP through optimization of only a small set of newly introduced parameters. 
Among them, prompt tuning utilizes learnable textual prompts to directly leverage pre-trained vision--language knowledge and achieves promising results.
Within this paradigm, existing methods~\cite{rasheed2023fine,zhu2026vtd} inherit the conventional design of vision--language models, relying on simple text templates (e.g., ``a video of a \{class\}'') to construct prompts. While videos encapsulate far more complex information than static images,  such sparse textual inputs fail to bridge the gap between dense visual content and abstract action categories.

To enrich textual information, large language models (LLMs) are leveraged to generate category descriptions in~\cite{chen2024ost,huang2024froster,jia2024generating}. Despite the improving performance, the inherent redundancy and noise in these descriptions are often overlooked. Specifically, LLM-generated texts are prompted merely by generic cues and category labels. They tend to be overly general~\cite{jia2024generating}, containing irrelevant or absent details for a given video instance, as shown in Figure~\ref{fig:intro}. Notably, the degree of alignment between these descriptions and individual video instances varies significantly even within the same category. Directly using these unprocessed texts may introduce semantic misalignment with the visual content, leading to underutilization and degrading the learning discriminability.

To overcome this limitation, we propose \textbf{S}patial-\textbf{T}emporal \textbf{A}ttributes enhanced prompt \textbf{W}eighting and \textbf{F}usion (ST-AWF), a novel PEFT framework that leverages prompt learning to bridge the visual-textual semantic gap.
In our method, LLM is employed to generate spatial and temporal attributes for each action category. These attributes are embedded into text prompts, replacing static class labels with expressive and context-aware descriptions.
To reduce redundancy and noisy matching between raw LLM outputs and each video, we design an adaptive attribute weighting mechanism. By computing the similarity between attribute embeddings and video features, our method suppresses irrelevant or noisy attributes, preserving only the most discriminative key textual prompts.
Finally, for fine-grained alignment, we propose a dual-attention cross-modal fusion module that combines spatial and temporal textual attributes with video features respectively. This ensures visual semantics are reinforced by complementary textual prompts, enhancing both discriminative power and generalization ability.

Main contributions of this work are summarized as follows:
\begin{itemize}

\item We propose ST-AWF, a novel prompt learning framework that leverages fine-grained spatial and temporal attributes to align with video features via a dual-attention cross-modal fusion mechanism, achieving better generalization ability.

\item We design a vision-guided attribute weighting mechanism that adaptively assigns higher weights to prompt embeddings of relevant textual attributes, effectively highlighting key spatial-temporal cues while mitigating noise and redundancy in textual descriptions.

\item Our method achieves state-of-the-art performance across a range of video recognition tasks including base-to-novel generalization, few-shot and zero-shot video recognition.
\end{itemize}

\section{Related Work}
\label{gen_inst}
\paragraph{CLIP-Based Action Recognition.}
Inspired by the CLIP strong generalization, numerous video action recognition methods have emerged, broadly classified into full-parameter fine-tuning~\cite{chen2024ost,kim2024leveraging,ni2022expanding} and parameter-efficient fine-tuning ~\cite{ju2022prompting,wasim2023vita,zhu2026vtd}. Among them, full-parameter fine-tuning  dominates. ViFi-CLIP~\cite{rasheed2023fine} shows that competitive baseline performance is attainable through direct training. TC-CLIP~\cite{kim2024leveraging} proposes  temporal context mechanism to aggregate global frame features for temporal modeling. However, full-parameter training tends to overfit, limiting performance in open-vocabulary tasks. To address this, Open-VCLIP~\cite{weng2023open} dynamically interpolates frozen CLIP weights with the current video learner during training, constraining deviation from the original feature space. FROSTER~\cite{huang2024froster} applies knowledge distillation to align with frozen CLIP via a customized residual module. ~\cite{chen2024ost,kim2024leveraging,long2025bdc} use weight ensembling to retain pre-trained knowledge. PEFT-based methods are generally categorized into prompt-based and adapter-based approaches. MSTA~\cite{chen2025efficient} inserts adapters into higher CLIP layers for efficient fine-tuning. Given PEFT advantages in computational cost and open-vocabulary performance, designing PEFT frameworks for video is essential.

\paragraph{Prompt Learning For CLIP.} Prompt learning first achieved success in natural language processing~\cite{lester2021power,li2021prefix} and was later adapted for downstream CLIP tasks. CoOp~\cite{zhou2022learning} pioneers replacing hand-crafted templates with optimized continuous learnable vectors, yielding strong few-shot image classification results. VPT~\cite{jia2022visual} explores visual prompting by inserting tokens into the vision encoder, while MaPLe~\cite{khattak2023maple} proposes synergistic prompt learning across both vision and language branches. In contrast to its rapid progress in image tasks, prompt learning for video action recognition remains limited~\cite{rasheed2023fine,wang2024vilt,wasim2023vita,zhu2026vtd}. Vita-CLIP~\cite{wasim2023vita} uses multimodal prompts to adapt CLIP to video tasks, effectively integrating video and text representations; ViLT-CLIP~\cite{wang2024vilt} transfers the frozen CLIP model to downstream video tasks via multimodal prompt learning and scene-guided optimization. We utilize explicit fine-grained spatiotemporal attribute text to enrich prompt semantic priors, enabling multimodal joint optimization through a deep cross-modal interaction architecture.

\section{Method}
\begin{figure}[htbp]
    \centering
    \includegraphics[width=0.92\linewidth]{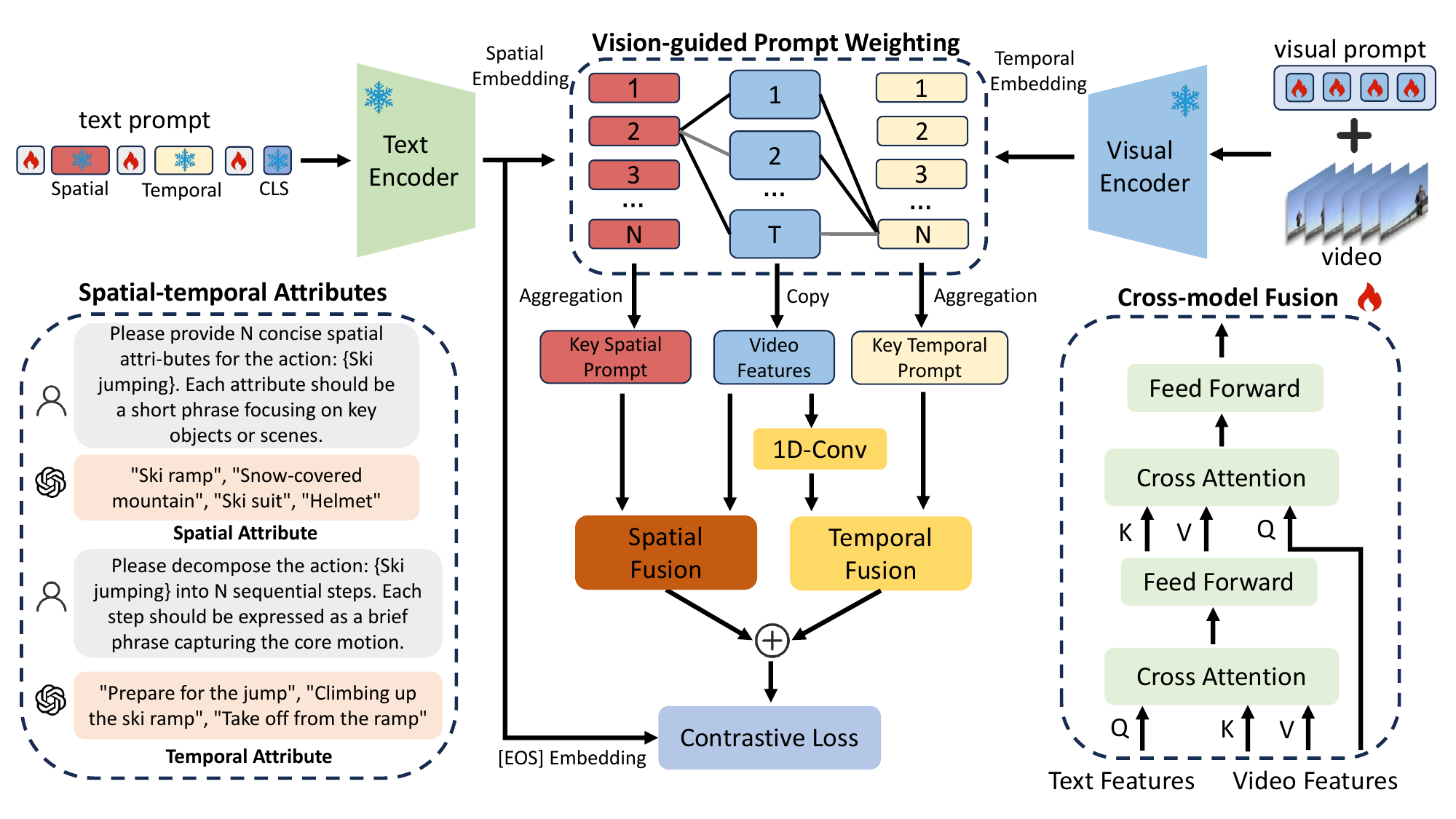}
    \caption{Overall framework of the proposed ST-AWF. Our method first decouples text prompt into Spatial and Temporal Attributes using LLM. These attributes are dynamically selected by a Vision-guided Prompt Weighting mechanism to generate key prompts. Refined text knowledge is then aligned with video via detailed Dual-attention Cross-modal Fusion.}
    \label{fig:method}
\end{figure}

The framework of ST-AWF, as illustrated in Figure~\ref{fig:method}, mainly consists of three core components: Spatial-temporal Attribute for enhanced prompting, Vision-guided Prompt Weighting for noise mitigation, and Dual-attention Cross-modal Fusion for deep alignment. First, we provide a brief overview about the application of CLIP to video action recognition in Section~\ref{pre}. Subsequently, we present a comprehensive description of the proposed method in the following subsections.

\subsection{Preliminaries}
\label{pre}
\paragraph{Video Action Recognition with CLIP}
Leveraging its strong representations from image-text pretraining, CLIP can be directly applied to video action recognition by encoding frame-wise features and aggregating them via temporal averaging.
For a $T$-frame video $V \in \mathbb{R}^{T \times H \times W \times 3}$ and its associated textual description $C$ (formatted as, e.g., ``a video of \{action\}''), the vision encoder $f_v$ and the text encoder $f_t$ of CLIP are employed to derive corresponding video and textual feature representations.
The training optimization objective is contrastive learning paradigm, maximizing the similarity between matched video-text pairs while minimizing that between mismatched pairs. This similarity is typically computed using the cosine similarity metric:
\begin{equation}
sim(v, c) = \frac{\langle v, c \rangle}{|v||c|},
v = f_v(V), c = f_t(C).
\end{equation}

\paragraph{Prompt Learning for CLIP} Compared to full-parameter fine-tuning of CLIP, prompt learning is a parameter-efficient paradigm. This method replaces human-crafted text with optimizable embeddings and visual prompts, maintaining a fixed backbone architecture while exclusively fine-tuning the added parameters. Specifically, continuous learnable soft prompt vectors are introduced into the text and vision branches, denoted as $[T_i]_{i=1}^{M}$ and $[V_i]_{i=1}^{N}$, respectively. In the task of video action recognition, the text branch creates inputs by concatenating soft prompts with the discrete label words of the target category labels. Correspondingly, the vision branch injects these prompts at the feature level by prepending them to extracted video patch representations, establishing consistent prompt utilization across modalities. The specific formulation is defined as follows:
\begin{equation}
P_t = [T_1][T_2] \dots [T_M][\text{CLS}], \quad P_v = [V_1][V_2] \dots [V_N][E_v]
\end{equation}
where CLS denotes the features of the label word for the category, and $E_v$ denotes the initial visual sequence features extracted through the patch embedding of ViT.

\subsection{Spatial-temporal Attributes Enhanced Prompting}
To enrich the textual information, we incorporate category descriptions into the text prompts. 
Similar to the ATPrompt~\cite{li2025advancing}, we embed corresponding attribute words into the input text prompts. In this work, we leverage GPT-5 to generate attribute descriptors for each action category. 
However, relying solely on  LLM to generate generalized action attribute descriptions fails to fully capture the unique characteristics of video actions, thus limiting the potential of attribute words to complement the text information. 
To address this, we take into account the specific characteristics of video data and propose a more targeted approach by constructing action category attribute descriptions from both spatial and temporal dimensions:
\begin{itemize}
\item Spatial attributes delineate static visual elements present throughout the entire video. These elements primarily consist of objects or scenes, such as interacting entities, tools, or background environments that are highly relevant to the action.
\item Temporal attributes execute a sequential decomposition of the video action, separating the action into a series of fine-grained sub-actions.
\end{itemize}

We employ a structured prompt strategy to guide the LLM in generating attribute words. To avoid information truncation due to the length limitations of the CLIP text encoder, we strictly control the output length in the prompt engineering process. This ensures that all generated attribute words are in phrase form, striking a balance between information completeness and model compatibility.
For each action category \{cls\}, we prompt LLM to obtain $N$ spatial attribute words and $N$ temporal attribute words, respectively. 

Following the generation of the corresponding spatial and temporal attribute word sets for each action category via the aforementioned two queries, we construct the complete text prompt. Each category corresponds to a unique text prompt, formulated as follows:
\begin{equation}
P_T = [T_{a}][A_1] \dots [A_N][T_{b}][B_1] \dots [B_N][T_{c}][\text{CLS}].
\end{equation}
Here, $\{[A_i]\}_{i=1}^N$ and $\{[B_i]\}_{i=1}^N$ represent the spatial and temporal text attribute words corresponding to the action category, respectively. $[T_a]$, $[T_b]$, and $[T_c]$ denote the learnable prompts for the spatial attributes, temporal attributes, and the class category with each consisting of the same number of soft tokens. 
This prompt design decouples spatial attributes, temporal attributes, and category and prevents different types of information from interfering with each other. In parallel to the text branch, we also introduce visual prompts by adding a set of learnable tokens to the input video frames, maintaining consistency with the prompt-based optimization paradigm.

By embedding spatiotemporal attribute words into the text prompts, we achieve the transfer of fine-grained spatiotemporal knowledge into the text representation space. This design enables the learnable soft tokens to continuously receive semantic guidance from the attribute tokens, guiding the model to understand the inherent patterns of actions and thereby improving its generalization ability.

\subsection{Vision-guided Prompt Weighting}

To enhance the alignment between spatiotemporal attribute prompts and the visual semantics, we introduce a visual-guided prompt weighting mechanism. The core idea of this module is to dynamically adjust the attribute weights based on the similarity between the visual feature and spatiotemporal attributes. This adaptive weighting approach effectively highlights key attributes that are highly relevant to the current video while suppressing irrelevant or redundant text features, thus achieving dual optimization in noise filtering and semantic focusing.

Specifically, after feeding the constructed text prompt $P_T$ into the text encoder, we obtain a sequence of token representations $\mathbf{\widetilde{W}} = [\mathbf{\widetilde{w}}_1, \dots, \mathbf{\widetilde{w}}_{M}] \in \mathbb{R}^{M \times d}$, 
where $M$ denotes the total number of tokens in the sequence and $d$ indicates the feature dimension. Subsequently, we extract the features of each attribute word from the sequence. Since attribute phrase may be tokenized into several sub-word tokens, we identify the corresponding token positions and aggregate their representations via average pooling to form a single representation for each attribute.  This yields $N$ spatial attribute embeddings $\mathbf{A} = [\mathbf{a}_1, \dots, \mathbf{a}_N] \in \mathbb{R}^{N \times d}$ and $N$ temporal attribute embeddings $\mathbf{B} = [\mathbf{b}_1, \dots, \mathbf{b}_N] \in \mathbb{R}^{N \times d}$, which is the same as the number of attribute words generated by the LLM. Concurrently, the video is fed into the vision encoder to extract the frame-level visual feature representations $\mathbf{V} = [\mathbf{v}_1, \mathbf{v}_2, \dots, \mathbf{v}_T] \in \mathbb{R}^{T \times d}$, where $T$ represents the number of video frames.

We first compute the cosine similarity matrix between the frame features of the video and the attribute text features of all categories. Using the spatial attributes of a single category as an example, the similarity between the $t$-th frame and the $i$-th spatial attribute $\mathbf{a}_i$ is calculated as follows:
\begin{equation}
s_{t,i}^{spa} = \frac{\mathbf{v}_t^\top \mathbf{a}_i}{|\mathbf{v}_t||\mathbf{a}_i|}
\end{equation}

Through the above computations, we obtain the similarity matrix between each frame and each spatial attribute. 
To calculate the matching score between the entire video and the attribute, we design a Top-$K$ frame filtering strategy.
Using the frame-level similarity, we compute the matching scores for spatial attribute $\mathbf{a}_i$ by selecting the $K$ frames that exhibit the highest similarities and averaging them:
\begin{align}
\Omega_i^{spa} =&\text{TopK}(\{s_{t,i}^{spa}\}_{t=1}^T, K) \\
w_i^{spa} &= \frac{1}{K} \sum_{t \in \Omega_i^{spa}} s_{t,i}^{spa}
\end{align}
where $\Omega_i^{spa}$ represents the index set of the $K$ frames with the highest similarity scores for the $i$-th spatial attribute.  In this way, only the frames correlated with the attributes participate in the score calculation, which effectively suppresses the interference of uninformative frames. Finally, the matching scores of all attributes are normalized to compute the weight of each attribute. These weights are subsequently applied to the attribute texts to formulate the key spatial prompt $\mathbf{P}_{\mathrm{spa}}$:
\begin{align}
\tilde{w}_i^{\mathrm{spa}} &= \frac{\exp(w_i^{\mathrm{spa}})}{\sum_{j=1}^N \exp(w_j^{\mathrm{spa}})} \\
\mathbf{P}&_{\mathrm{spa}} = \sum_{i=1}^N \tilde{w}_{i}^{\mathrm{spa}} \cdot \mathbf{a}_i
\end{align}

Similarly, the key temporal prompt $\mathbf{P}_{\mathrm{tem}} = \sum_{i=1}^M \tilde{w}_i^{\mathrm{tem}} \cdot \mathbf{b}_i$ is computed for the temporal attributes. These weighted key attribute representations are subsequently fed into the cross-modal fusion module.

\subsection{Dual-attention Cross-modal Fusion}
To further obtain features with consistent visual-textual semantics, we perform cross-modal fusion between the text and visual modalities. We design a dual-branch spatiotemporal cross-modal fusion module that combines spatiotemporal key attribute text features with video features separately. Moreover, we implement bidirectional cross-attention in both branches to facilitate cross-modal knowledge interaction. The architecture consists of two stages: the first cross-attention layer aligns the text and video modalities, while the second layer enhances the video representation, thereby further improving the performance of model.

Taking spatial fusion as an example, in the first cross-attention layer, we utilize the key spatial prompt $\mathbf{P}_{\mathrm{spa}}$ as the query $\mathbf{Q}$, alongside the video features $\mathbf{V}$ as both the key $\mathbf{K}$ and the value $\mathbf{V}$. We uses text information to refine the video features:
\begin{align}
\mathbf{Q}_1 = \mathbf{P}_{spa}\mathbf{W}_{Q1}, \quad
&\mathbf{K}_1 = \mathbf{V}\mathbf{W}_{K1}, \quad
\mathbf{V}_1 = \mathbf{V}\mathbf{W}_{V1} \\
\mathbf{Z}_1 =& \text{Softmax}\left(\frac{\mathbf{Q}_1\mathbf{K}_1^\top}{\sqrt{d_k}}\right)\mathbf{V}_1 \\
\tilde{\mathbf{P}}_{spa} &= \mathbf{P}_{spa} + \text{FFN}(\mathbf{Z}_1)
\end{align}
where $\mathbf{W}_{Q1}$, $\mathbf{W}_{K1}$, and $\mathbf{W}_{V1}$ are learnable linear projection, and $d_k$ is the scaling factor. Through this layer, we obtain the aligned attribute knowledge  $\tilde{\mathbf{P}}_{spa}$, which extracts relevant visual context.

In the second cross-attention layer, we inject this aligned attribute knowledge back into the visual space to enhance the visual features with semantically relevant attribute information. We use the original video features $\mathbf{V}$ as the Query, and the output of the first layer, $\tilde{\mathbf{P}}_{spa}$, as the Key and Value:
\begin{align}
\mathbf{Q}_2 = \mathbf{V}\mathbf{W}_{Q2}, \quad
&\mathbf{K}_2 = \tilde{\mathbf{P}}_{spa}\mathbf{W}_{K2}, \quad
\mathbf{V}_2 = \tilde{\mathbf{P}}_{spa}\mathbf{W}_{V2} \\
\mathbf{Z}_2 &= \text{Softmax}\left(\frac{\mathbf{Q}_2\mathbf{K}_2^\top}{\sqrt{d_k}}\right)\mathbf{V}_2 \\
\tilde{\mathbf{V}}&_{spa} = \mathbf{V} + \text{FFN}(\mathbf{Z}_2)
\end{align}
After the computation through the two cross-attention layers, we obtain the video features $\tilde{\mathbf{V}}_{spa}$ fused with the spatial text attributes.

For the temporal fusion module, considering the differences between spatial and temporal text attributes, we introduce a temporal modeling module to perform temporal enhancement on the video. Following the ALT ~\cite{chen2024align}, we use 1D-Conv for the corresponding operation, which efficiently aggregate local temporal dependencies with minimal computational overhead. Before the video features are fed into the fusion module, temporal modeling is additionally performed on them:
\begin{equation}
    \mathbf{V} = \mathbf{V} + \text{Conv1D}(\mathbf{V})
\end{equation}
Subsequently, following procedure similar to  the spatial fusion module, the video features $\mathbf{V}$ and the key temporal prompt $\mathbf{P}_{\mathrm{tem}}$ are jointly input into the temporal fusion module. This process ultimately yields the video features $\tilde{\mathbf{V}}_{\mathrm{tem}}$ integrated with the temporal attributes. Finally, we apply a residual connection to the spatially enhanced and temporally enhanced video features derived from the two branches. This operation generates the global video representation $\mathbf{V}_{\mathrm{final}}$, which is utilized for the final classification computation:
\begin{equation}
\mathbf{V}_{final} = \tilde{\mathbf{V}}_{spa} + \tilde{\mathbf{V}}_{tem}
\end{equation}

\subsection{Training Loss}
After the cross-modal fusion, we apply average pooling to the video feature sequence $\mathbf{V}_{final}$ along the temporal dimension: $\mathbf{z} = \text{AvgPool}(\mathbf{V}_{final})$, to obtain the global video representation. Simultaneously, we extract the [EOS] token feature from the text prompt sequence to serve as the text representation $\mathbf{t}_k$ for the corresponding category. During the training phase, the model is optimized by minimizing the cross-entropy loss:
\begin{equation}
    \mathcal{L} = -\log \frac{\exp(\cos(\mathbf{z}, \mathbf{t}_y)/\tau)}{\sum_{k=1}^K \exp(\cos(\mathbf{z}, \mathbf{t}_k)/\tau)}
\end{equation}
where $y$ represents the ground-truth action label corresponding to the video, $\cos(\cdot, \cdot)$ denotes the cosine similarity, and $\tau$ is the temperature hyperparameter. Throughout the entire training process, the parameters of the pre-trained CLIP backbone are kept frozen, with optimization and adjustment applied only to the introduced learnable soft prompt vectors and the multi-modal fusion module.

\begin{table}[!htbp]
\centering
\caption{Base to novel generalization. HM denotes harmonic mean, balancing the performance between base and novel classes. The \textbf{best} and the \underline{second-best} results are highlighted. $\dagger$ denotes the results reproduced with our implementation using standard CLIP.}
\setlength{\tabcolsep}{3pt}
\label{base-to-novel}
\resizebox{\textwidth}{!}{
\begin{tabular}{lc ccc | ccc | ccc | ccc}
\toprule
\multirow{2}{*}{\textbf{Method}} & \multirow{2}{*}{\shortstack{\textbf{Trainable} \\ \textbf{Param (M)}}} & \multicolumn{3}{c}{\textbf{HMDB-51}} & \multicolumn{3}{c}{\textbf{UCF-101}} & \multicolumn{3}{c}{\textbf{SSv2}} & \multicolumn{3}{c}{\textbf{K-400}} \\
\cmidrule(lr){3-5} \cmidrule(lr){6-8} \cmidrule(lr){9-11} \cmidrule(lr){12-14}
& & Base & Novel & HM & Base & Novel & HM & Base & Novel & HM & Base & Novel & HM \\
\midrule
Vanilla CLIP\cite{radford2021learning} & - & 53.3 & 46.8 & 49.8 & 78.5 & 63.6 & 70.3 & 4.9 & 5.3 & 5.1 & 62.3 & 53.4 & 57.5 \\
ActionCLIP\cite{wang2021actionclip} & 168.5 & 69.1 & 37.3 & 48.4 & 90.1 & 58.1 & 70.6 & 13.3 & 10.1 & 11.5 & 61.0 & 46.2 &  52.6 \\
X-CLIP\cite{ni2022expanding} & 131.5 & 69.4 & 45.5 & 55.0 & 89.9 & 58.9 & 71.2 & 8.5 & 6.6 & 7.4 & 74.1 & 56.4 & 64.0 \\
PromptCLIP\cite{ju2022prompting} & 5.0 & 46.2 & 16.0 & 23.8 & 90.5 & 40.4 & 55.9 & 8.3 & 5.3 & 6.5 & 69.7 & 37.6 & 48.8 \\
ViFi-CLIP\cite{rasheed2023fine} & 124.7 & 73.8 & 53.3 & 61.9 & 92.9 & 67.7 & 78.3 & 16.2 & 12.1 & 13.9 & 76.4 & 61.1 & 67.9\\
ViLT-CLIP\cite{wang2024vilt} & 4.5 & \underline{76.7} & \underline{57.5} & \underline{65.7} & 95.2 & 70.5 & 81.0 & 17.3 & 12.8 & 14.7 & 77.4 & 63.0 & 69.5 \\
OST\cite{chen2024ost} & 149.6 & 75.1 & 34.4 & 47.2 & \textbf{96.1} & 68.9 & 80.3 & 15.3 & 11.5 & 13.1 & 75.4 & 59.6 & 66.6\\
MSTA $\dagger$ \cite{chen2025efficient} & 8.7 & 75.7 & 51.0 & 60.9 & 95.4 & 64.9 & 77.3 & 17.4 & 5.8 & 8.7 & 77.4 & 59.1 & 67.0 \\
VTD-CLIP \cite{zhu2026vtd} & 3.5 & 73.1 & 47.1 & 57.3 & 95.5 & \underline{73.7} & \underline{83.2} & \underline{17.8} & \underline{13.9} & \underline{15.4} & \textbf{78.5} & \underline{63.5} & \underline{70.1} \\
\textbf{ST-AWF(Ours)} & 5.3 & \textbf{76.9} & \textbf{58.5} & \textbf{66.5} & \underline{95.7} & \textbf{75.5} & \textbf{84.5} & \textbf{18.5} & \textbf{14.1} & \textbf{16.0} & \underline{77.9} & \textbf{64.0} & \textbf{70.3}\\
\bottomrule
\end{tabular}
}
\end{table}

\begin{table}[!htbp]
\centering
\caption{Few-shot setting. We conduct experiments with 2, 4, 8, and 16 video samples per category for training. The \textbf{best} and the \underline{second-best} results are highlighted. $\dagger$ denotes our implementation based on standard CLIP.}
\setlength{\tabcolsep}{3pt}
\label{few-shot}
\resizebox{\textwidth}{!}{
\begin{tabular}{lc cccc | cccc | cccc}
\toprule
\multirow{2}{*}{\textbf{Method}} & \multirow{2}{*}{\shortstack{\textbf{Trainable} \\ \textbf{Param (M)}}} & \multicolumn{4}{c}{\textbf{HMDB-51}} & \multicolumn{4}{c}{\textbf{UCF-101}} & \multicolumn{4}{c}{\textbf{SSv2}} \\
\cmidrule(lr){3-6} \cmidrule(lr){7-10} \cmidrule(lr){11-14}
& & $K=2$ & $K=4$ & $K=8$ & $K=16$ & $K=2$ & $K=4$ & $K=8$ & $K=16$ & $K=2$ & $K=4$ & $K=8$ & $K=16$ \\
\midrule
Vanilla CLIP \cite{radford2021learning} & - & 41.9 & 41.9 & 41.9 & 41.9 & 63.6 & 63.6 & 63.6 & 63.6 & 2.7 & 2.7 & 2.7 & 2.7 \\
ActionCLIP \cite{wang2021actionclip} & 168.5 & 47.5 & 57.9 & 57.3 & 59.1 & 70.6 & 71.5 & 73.0 & 91.4 & 4.1 & 5.8 & 8.4 & 11.1 \\
X-CLIP \cite{ni2022expanding} & 131.5 & 53.0 & 57.3 & 62.8 & 64.0 & 48.5 & 75.6 & 83.7 & 91.4 & 3.9 & 4.5 & 6.8 & 10.0 \\
PromptCLIP \cite{ju2022prompting} & 5.0 & 39.7 & 50.7 & 56.0 & 62.4 & 71.4 & 79.9 & 85.7 & 89.9 & 4.4 & 5.1 & 6.1 & 9.7 \\
ViFi-CLIP \cite{rasheed2023fine} & 124.7 & 57.2 & 62.7 & 64.5 & 66.8 & 80.7 & 85.1 & 90.0 & 92.7 & 6.2 & 7.4 & 8.5 & \textbf{12.4} \\
OST\cite{chen2024ost} & 149.6 & \underline{59.1} & \underline{62.9} & 64.9 & \underline{68.2} & \underline{82.5} & \underline{87.5} & \underline{91.7} & \textbf{93.9} & \underline{7.0} & 7.7 & \underline{8.9} & \underline{12.2} \\
MSTA $\dagger$ \cite{chen2025efficient} & 8.7 & 56.8 & 59.8 & \underline{65.0} & 66.8 & 82.1 & \underline{87.5} & 90.8 & \underline{93.6} & 6.6 & 7.5 & 8.8 & 11.8 \\
VTD-CLIP \cite{zhu2026vtd} & 3.5 & 54.0 & 59.3 & 64.3 & 67.7 & 80.7 & 86.5 & 91.3 & 92.6 & 5.1 & \underline{7.8} & 8.4 & 12.0 \\
\textbf{ST-AWF(Ours)} & 5.3 & \textbf{60.1} & \textbf{63.3} & \textbf{65.7} & \textbf{68.3} & \textbf{83.6} & \textbf{88.7} & \textbf{92.2} & 93.5 &  \textbf{7.1} & \textbf{8.0} & \textbf{9.2} & \textbf{12.4}\\
\bottomrule
\end{tabular}
}
\end{table}

\section{Experiments}

\subsection{Experimental Setup}
\paragraph{Datasets.} We conduct experiments across five benchmark datasets for video action recognition: Kinetics-400~\cite{carreira2017quo}, Kinetics-600\cite{carreira2018short}, UCF-101~\cite{soomro2012ucf101}, HMDB-51~\cite{kuehne2011hmdb}, and Something-Something V2~\cite{goyal2017something}. The evaluation protocol includes base-to-novel generalization, few-shot recognition, and zero-shot recognition. Additional details are provided in the Appendix.

\paragraph{Implementation Details.} All experiments utilize the frozen ViT-B/16 network of CLIP. To validate the open-vocabulary capability of the proposed method, we evaluate base-to-novel generalization on HMDB-51, Kinetics-400, UCF-101, and Something-Something V2; few-shot on HMDB-51, UCF-101, and SSv2; and zero-shot on HMDB-51, Kinetics-600, UCF-101. For each category, we generate $N=3$ spatial and temporal attribute words, respectively, and set the top $K$ frame to $K = 16$ during the generation of the key prompt. All models are trained across eight NVIDIA RTX 3090 GPUs. Additional details are provided in the Appendix.

\subsection{Main Results}
To comprehensively and fairly evaluate the effectiveness of the proposed framework, our main experiments focus on comparing ST-AWF with state-of-the-art parameter-efficient fine-tuning methods. And we also include comparisons with several classic video full-parameter fine-tuning methods.

\paragraph{Base-to-novel generalization.} 
In Table ~\ref{base-to-novel}, we compare our method with other CLIP-based methods under the base-to-novel setting. Our method 
achieves the best performance in terms of HM across all four datasets, indicating a superior balance between base and novel classes. Meanwhile, compared to several fully fine-tuned methods, our approach achieves better results with  fewer trainable parameters. Notably, our approach shows clear advantages on novel classes, achieving improvements of 1.0\%, 1.8\%, 0.2\% and 0.5\% on the four datasets respectively, which highlights its strong generalization capability to unseen categories.

\paragraph{Few-shot video recognition.}
We assess the learning capability and generalization potential of our model when in the difficult all-way few-shot conditions. The comparison results on three datasets are presented in Table ~\ref{few-shot}. Our approach achieved 11 out of 12 best performances across different sample settings for all datasets, with improvements of up to 1.2\% over competing methods. In particular, under extremely few-shot settings (e.g., $K=2,4$), our method shows superior performance, demonstrating strong data efficiency.

\paragraph{Zero-shot video recognition.}
\begin{wraptable}{r}{0.50\textwidth}
\vspace{-1.2em}
\centering
\captionsetup{font=small}
\caption{Zero-shot video recognition. The results are top-1 accuracies with mean and standard deviation on the evaluation across three validation splits each dataset. The \textbf{best} and the \underline{second-best} results are highlighted. $\dagger$ denotes our implementation based on standard CLIP.}
\label{tab:zero-shot}
\setlength{\tabcolsep}{3pt}
\footnotesize
\resizebox{0.50\textwidth}{!}{%
\begin{tabular}{l|c c c}
\toprule
\textbf{Method} & \multicolumn{1}{c}{\textbf{HMDB-51}} & \multicolumn{1}{c}{\textbf{UCF-101}} & \multicolumn{1}{c}{\textbf{K600}} \\
\midrule
Vanilla CLIP\cite{radford2021learning} & 40.8 $\pm$ 0.3 & 63.2 $\pm$ 0.2 & 59.8 $\pm$ 0.3 \\
ActionCLIP\cite{wang2021actionclip} & 40.8 $\pm$ 5.4 & 58.3 $\pm$ 3.4 & 66.7 $\pm$ 1.1 \\
X-CLIP\cite{ni2022expanding} & 44.6 $\pm$ 5.2 & 72.0 $\pm$ 2.3 & 65.2 $\pm$ 0.4 \\
Vita-CLIP\cite{wasim2023vita} & \underline{48.6 $\pm$ 0.6} & \underline{75.0 $\pm$ 0.6} & 67.4 $\pm$ 0.5 \\
ViLT-CLIP\cite{wang2024vilt} & 45.3 $\pm$ 0.9  & 73.6 $\pm$ 1.1 & - \\
MSTA $\dagger$ \cite{chen2025efficient} & 45.8 $\pm$ 0.6 & 72.1 $\pm$ 1.0 & \underline{67.8 $\pm$ 0.4} \\
\textbf{ST-AWF(Ours)} & \textbf{49.3 $\pm$ 1.0} & \textbf{76.3 $\pm$ 0.5} & \textbf{69.0 $\pm$ 0.3} \\
\bottomrule
\end{tabular}%
}
\end{wraptable}
In Table \ref{tab:zero-shot}, we present our zero-shot video recognition results. In this setting, all models are trained on the Kinetics-400 dataset and directly evaluated on downstream datasets to assess its generalization capability to unseen datasets.
Our method consistently outperforms existing approaches across all datasets, achieving state-of-the-art performance on HMDB-51, UCF-101, and Kinetics-600. Compared to the second-best method, our model achieves consistent improvements of approximately +0.7\% on HMDB-51, +1.3\% on UCF-101, and +1.6\% on Kinetics-600, highlighting its effectiveness across different datasets.
These results strongly indicate that our approach effectively mitigates overfitting to the source domain, thereby preserving robust generalization to unseen data distributions.

\subsection{Ablation Studies}
We conduct ablation studies under the base-to-novel setting, as shown in Table~\ref{tab:ablation}. To facilitate fast ablation, the reported results are averaged over two primary datasets: HMDB-51 and UCF-101.

\begin{table*}[htbp]
  \centering
  \caption{Ablation studies over two datasets under the base-to-novel generalization setting. Results are averaged across UCF-101 and HMDB-51.}
  \label{tab:ablation}
  \footnotesize
  \setlength{\tabcolsep}{3pt}
  \renewcommand{\arraystretch}{1.02}

  \begin{subtable}[t]{0.38\textwidth}
    \centering
    \resizebox{\linewidth}{!}{%
      \begin{tabular}{ccc|ccc}
        \toprule
        Attribute & Fusion & Weighting & Base & Novel & HM \\
        \midrule
        $\times$ & $\times$ & $\times$ & 82.7 & 56.8 & 67.3 \\
        $\checkmark$ & $\times$ & $\times$ & 84.3 & 64.6 & 73.2 \\
        $\checkmark$ & $\checkmark$ & $\times$ & 85.1 &  65.2 &  73.9 \\
        $\checkmark$ & $\checkmark$ & $\checkmark$ & 86.3 & 67.0 & 75.4 \\
        \bottomrule
      \end{tabular}%
    }

    \par\smallskip
    \caption{Ablation on different components.}
    \label{tab:ablation-components}
  \end{subtable}
  \hfill
  \begin{subtable}[t]{0.35\textwidth}
    \centering
    \resizebox{\linewidth}{!}{%
      \begin{tabular}{c|ccc}
        \toprule
        Attribute Setting & Base & Novel & HM \\
        \midrule
        Irrelevant & 83.2 & 57.9 & 68.3 \\
        LLMs-Direct & 85.3 & 61.1 & 71.2   \\
        Spatial Only & 85.6 & 63.9 & 73.2 \\
        Temporal Only & 86.4 & 65.0 & 74.2 \\
        Spatial-Temporal & 86.3 & 67.0 & 75.4 \\
        \bottomrule
      \end{tabular}%
    }

    \par\smallskip
    \caption{Ablation on attribute design.}
    \label{tab:ablation-attributes}
  \end{subtable}
  \hfill
  \begin{subtable}[t]{0.23\textwidth}
    \centering
    \resizebox{\linewidth}{!}{%
      \begin{tabular}{c|ccc}
        \toprule
        $K$ & Base & Novel & HM \\
        \midrule
        1 & 85.5 & 65.9 & 74.4 \\
        8 & 86.0 & 65.8 & 74.6 \\
        16 & 86.3 & 67.0 & 75.4 \\
        24 & 86.3 & 66.9 & 75.3 \\
        32 & 86.2 & 66.0 & 74.8 \\
        \bottomrule
      \end{tabular}%
    }

    \par\smallskip
    \caption{Ablation on K.}
    \label{tab:ablation-k}
  \end{subtable}

  \medskip

  \begin{subtable}[t]{0.24\textwidth}
    \centering
    \resizebox{\linewidth}{!}{%
      \begin{tabular}{c|ccc}
        \toprule
        $N$ & Base & Novel & HM \\
        \midrule
        2 & 85.8 & 66.1 & 74.7 \\
        3 & 86.3 & 67.0 & 75.4 \\
        4 & 86.2 & 66.7 & 75.2 \\
        \bottomrule
      \end{tabular}%
    }

    \par\smallskip
    \caption{Ablation on attribute number.}
    \label{tab:attribute-number}
  \end{subtable}
  \hfill
  \begin{subtable}[t]{0.36\textwidth}
    \centering
    \resizebox{\linewidth}{!}{%
      \begin{tabular}{c|ccc}
        \toprule
        Fusion & Base & Novel & HM \\
        \midrule
        MLP & 86.6 & 65.3 & 74.4 \\
        Single Attention & 86.1 & 65.9 & 74.7 \\
        Dual Attention & 86.3 & 67.0 & 75.4 \\
        \bottomrule
      \end{tabular}%
    }

    \par\smallskip
    \caption{Ablation on different cross-modal fusion method.}
    \label{tab:ablation-fusion}
  \end{subtable}
  \hfill
  \begin{subtable}[t]{0.36\textwidth}
    \centering
    \resizebox{\linewidth}{!}{%
      \begin{tabular}{c|ccc}
        \toprule
        Temporal & Base & Novel & HM \\
        \midrule
        None & 85.4 & 64.9 & 73.8 \\
        Self-Attention & 85.8 & 65.7 & 74.4 \\
        1D-Conv & 86.3 & 67.0 & 75.4 \\
        \bottomrule
      \end{tabular}%
    }

    \par\smallskip
    \caption{Ablation on temporal module.}
    \label{tab:ablation-temporal}
  \end{subtable}
\end{table*}

\paragraph{Component Analysis.} 
To evaluate the contribution of each component, we conduct a progressive ablation study in Table~\ref{tab:ablation-components}. Starting with prompt tuning the original CLIP~\cite{rasheed2023fine} without extra modules, we first add LLM-generated spatial-temporal attributes to the text prompts, substantially improving novel-class accuracy. Fusing video features directly with the pooling attributes then yields consistent gains. Finally, introducing the Vision-guided Prompt Weighting mechanism achieves optimal overall performance. Compared to the baseline, our complete framework significantly improves Base, Novel, and HM by 3.6\%, 10.2\%, and 8.1\%, respectively.

\paragraph{Different Attribute Design Analysis.}
We explore different attribute texts: manually selected class-irrelevant attributes and those directly generated by LLMs. As shown in Table~\ref{tab:ablation-attributes}, irrelevant attributes yield the lowest performance, while LLM-generated ones improve but still underperform well-designed attributes. Both spatial-only and temporal-only attributes perform better, with temporal ones slightly superior, reflecting motion cues' importance in videos. Combining spatial and temporal attributes achieves the best results, highlighting their complementarity.

\paragraph{Top-K Analysis.}
We investigate the impact of filter frame count K on matching performance in Table~\ref{tab:ablation-k}. K=1 selects the most relevant frame, while K=32 average-pools all frames.  Balancing accuracy and efficiency, we adopt K=16 as optimal configuration for our framework.

\paragraph{Attribute Number Analysis.}
We investigate the influence of attributes numbers in Table~\ref{tab:attribute-number}. Results show that the model achieves its optimal performance at $N=3$. Utilizing fewer attributes limits the capacity of textual semantics, while generating excessive attributes slightly degrades generalization. 
\paragraph{Multi-modal Fusion Mechanisms Analysis.}
We evaluate the impact of different multi-modal fusion modules, including MLP and one-step cross-attention.
As shown in Table \ref{tab:ablation-fusion}, compared to the MLP,  attention mechanisms effectively improve generalization. 
Notably, the Dual Attention achieves the best overall performance, boosting the HM to 75.4\%. This indicates that a more comprehensive interaction between modalities leads to better alignment and improved recognition performance.
\paragraph{Temporal Module Analysis.} To investigate the impact of different temporal module in the temporal fusion, we compare three variants: (1) no temporal module, the same as spatial fusion, (2) self attention, and (3) 1D convolution. As shown in Table \ref{tab:ablation-temporal}, temporal modeling consistently improves performance, with 1D convolution achieving the best results.

\section{Visualization}
\label{sec:vis}
\subsection{Visualizations of Attribute Weighting}
\begin{figure}[htbp]
    \centering
    \begin{subfigure}[b]{0.46\textwidth}
        \centering
        \includegraphics[width=\textwidth]{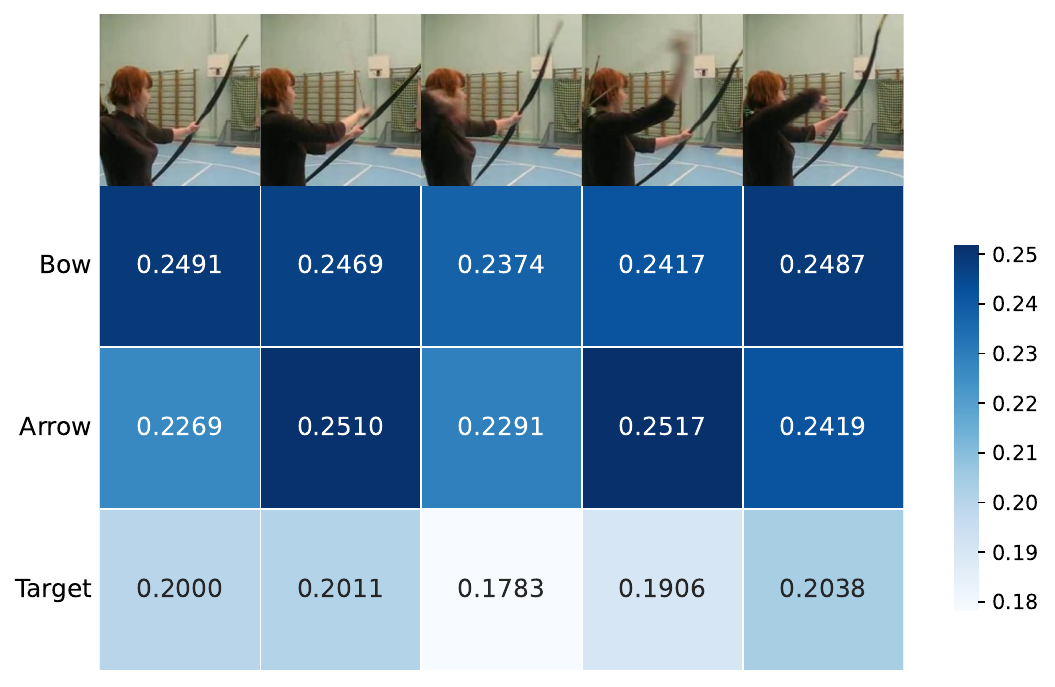}
        \caption{Archery}
        \label{fig:weight1}
    \end{subfigure}
    \hfill
    \begin{subfigure}[b]{0.51\textwidth}
        \centering
        \includegraphics[width=\textwidth]{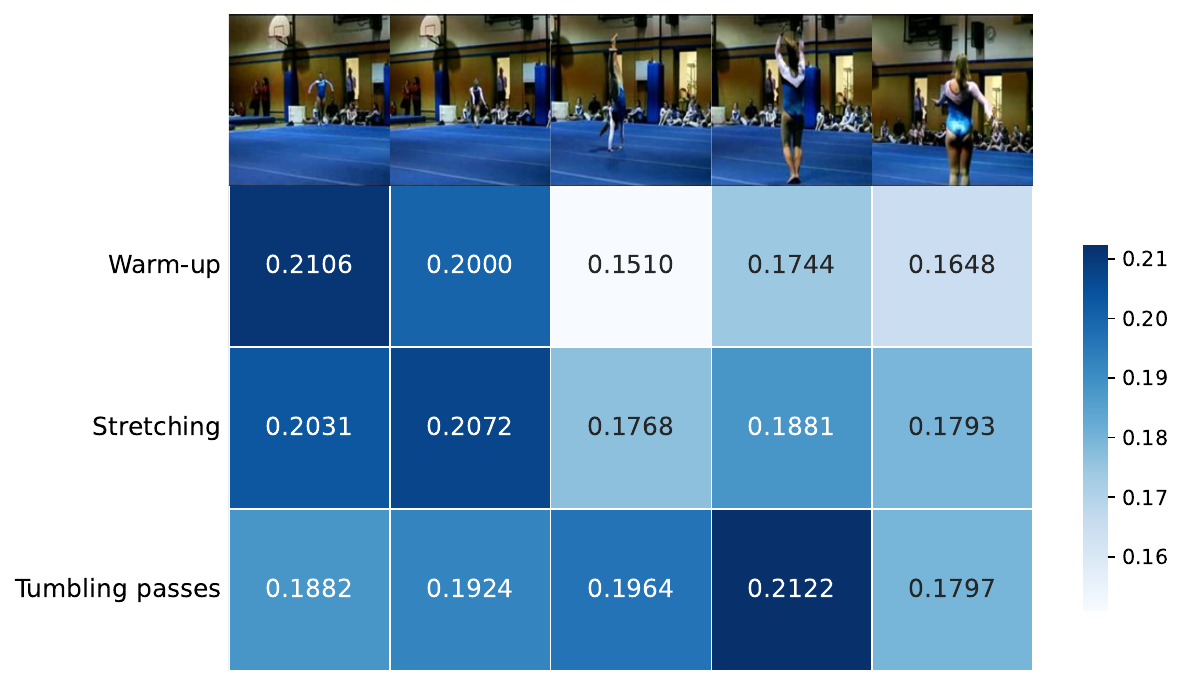}
        \caption{Floor Gymnastics}
        \label{fig:weight2}
    \end{subfigure}
    \caption{Visualization of dynamic attribute similarities learned by ST-AWF for Archery and Floor Gymnastics. The heatmaps illustrate how attribute similarities adapt across temporal frames to capture evolving action semantics. Darker colors indicate higher similarity scores.}
    \label{fig:weight_comparison}
\end{figure}

To better understand ST-AWF, we visualize the similarities assigned to spatial and temporal attributes in Figure~\ref{fig:weight_comparison}. In ``Archery'', the core interactive objects, ``Bow'' and ``Arrow'', consistently receive higher similarities than ``Target'', while the similarity of ``Arrow'' fluctuates across frames and peaks at key interaction moments (Figure~\ref{fig:weight1}). In ``Floor Gymnastics'', the model initially emphasizes ``Warm-up'' and ``Stretching'', then adaptively shifts its focus to ``Tumbling passes'' as the action progresses, with a notable peak at the 4th frame (Figure~\ref{fig:weight2}). These observations demonstrate that ST-AWF dynamically adjusts attribute importance according to evolving video content, effectively capturing fine-grained discriminative cues while reducing the influence of irrelevant information.

\begin{figure}[htbp]  
    \centering
    \includegraphics[width=1.0\textwidth]{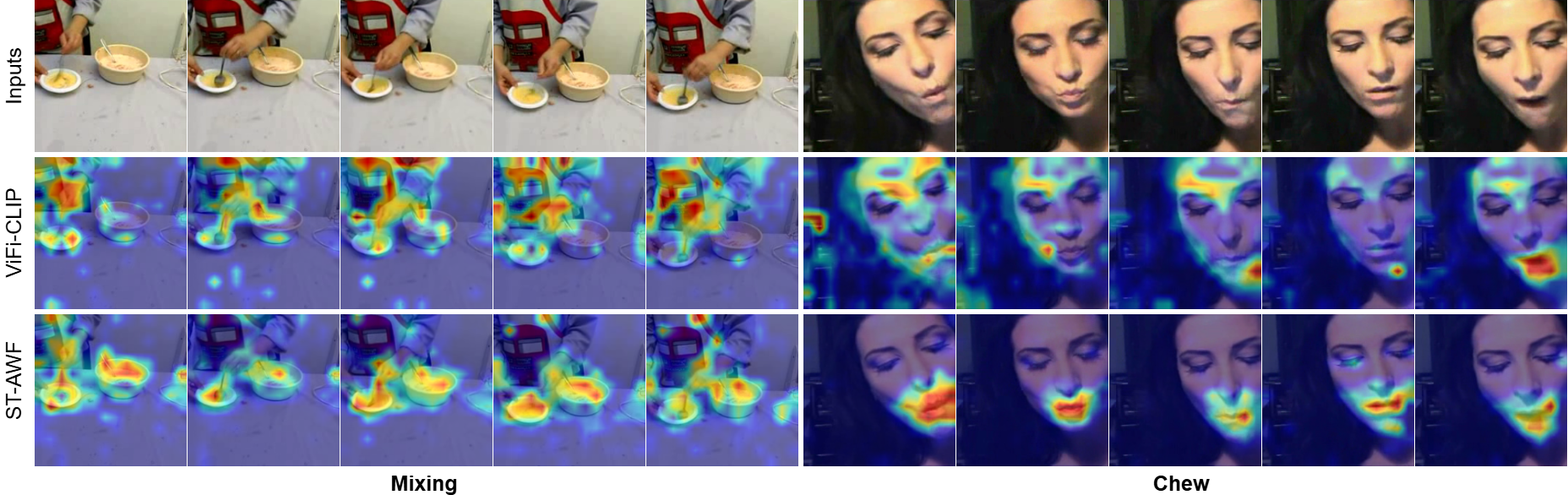}
    \caption{Qualitative comparison of attention maps between the baseline ViFi-CLIP and our proposed ST-AWF. The top row shows the input video frames for the ``Mixing'' and ``Chew'' actions.}
    \label{fig:attention_map}
\end{figure}

\subsection{Visualizations of Attention Maps}
To qualitatively evaluate the representation learning capability of our model, we visualize the attention maps generated by our proposed ST-AWF and compare with  ViFi-CLIP~\cite{rasheed2023fine}. As illustrated in Figure~\ref{fig:attention_map}, we select two video sequences: ``Mixing'' and ``Chew''. The visualizations show that ViFi-CLIP exhibits noisy attention, often focusing on irrelevant backgrounds or static body parts. In contrast, ST-AWF produces more concentrated and semantically meaningful attention, accurately highlighting hand-object interactions in ``Mixing'' and mouth movements in ``Chew''. These results demonstrate ST-AWF's ability to suppress spatial-temporal noise and capture fine-grained discriminative cues.

\section{Conclusion}
In this paper, we propose the ST-AWF framework, which enhances CLIP for video action recognition. We utilize LLM-generated spatial-temporal attributes to enrich textual representations. We further employ vision-guided prompt weighting to identify the key prompt. Finally, dual-attention cross-modal fusion is used to fully align the key prompt with video features. Experiments on multiple benchmarks demonstrate that our method achieves strong generalization and consistently outperforms competitive baselines. Limitations and possible future work are discussed in the Appendix.

\section{Acknowledgements}
This work was supported in part by the National Natural Science Foundation of China (U22A2095, 62276281) and the Guangdong Basic and Applied Basic Research Foundation, China (2024A1515011882).

\bibliographystyle{splncs04}
\bibliography{neurips_2026}

\newpage
\appendix
\appendix
\section*{Appendix}

In this appendix, we provide supplementary materials to further support the claims, methodology, and experimental details of our method. The contents are structured as follows: Section \ref{sec:dataset} details the datasets and implementation settings; Section \ref{sec:attr} provides the demonstration of spatiotemporal attributes generated via LLM;
Section \ref{sec:addition} provides more experiments; Section~\ref{sec:social} discusses both potential positive and negative societal impacts and Section \ref{sec:limitations} discusses the limitations of this work and potential future works.

\section{Experimental Details}
\label{sec:dataset}
\subsection{Datasets}
\label{subsec:dataset_details}

We conduct experiments on five widely used video action recognition datasets: Kinetics-400~\cite{carreira2017quo}, Kinetics-600~\cite{carreira2018short}, UCF-101 \cite{soomro2012ucf101}, HMDB-51~\cite{kuehne2011hmdb}, and Something-Something v2~\cite{goyal2017something}.

\textbf{Kinetics-400(K400).} Kinetics-400 \cite{carreira2017quo} is a large-scale dataset for video action recognition, consisting of approximately 240,000 training videos and 20,000 validation videos across 400 human action categories. Each video clip is approximately 10 seconds long and is sourced from YouTube. 

\textbf{Kinetics-600(K600).} Kinetics-600 \cite{carreira2018short} is an expanded version of the K400 dataset, containing around 480,000 video clips and covering 600 action classes. The videos are divided into 390,000 for training, 30,000 for validation, and 60,000 for testing.

\textbf{UCF-101.} UCF-101~\cite{soomro2012ucf101} is a widely used dataset for action recognition in the wild, consisting of 13,320 video clips from 101 categories It is collected from YouTube. There are three splits of the training and testing data.

\textbf{HMDB-51.} HMDB-51~\cite{kuehne2011hmdb} is a relatively small but challenging dataset containing 6,849 video clips distributed among 51 distinct action categories. The actions are collected from various sources, such as movies and online videos.

\textbf{Something-Something v2 (SSv2).}  SSv2~\cite{goyal2017something} is a motion-centric dataset that focuses on fine-grained human-object interactions. It contains 220,847 videos across 174 categories. It is highly temporal biased compared to other datasets.

\subsection{Task Settings and Hyper-parameters}
\label{subsec:hyperparameters}
In this section, we provide detailed experimental settings and hyper-parameter configurations for different benchmarks. For these tasks, we mainly follow the protocols of ViFi-CLIP~\cite{rasheed2023fine}.

\textbf{Zero-shot Recognition.} In the zero-shot transfer setting, we train the model on the source dataset (K400) and directly evaluate it on downstream target datasets (HMDB-51, UCF-101, and K600) without any further parameter updates. On UCF-101 and HMDB-51, the evaluations are conducted on three official splits of the test data. For K600, following~\cite{chen2021elaborative}, we use three splits randomly selected from 160 out of the 220 novel categories not present in K400. We report the average accuracy and standard deviation.

We adopt ViT-B/16 as the backbone. Each video is sampled to 32 frames for training and single-view inference is adopted during validation. We use the AdamW optimizer with $\beta_1$ = 0.9, $\beta_2$ = 0.98 and a weight decay of 1e-3. We only optimize the learnable prompts and the fusion model while keeping the backbone completely frozen. We set the context length to 16 for both visual and textual prompts, and the prompt depths for both modalities to 9. For our proposed attribute prompts, we employ 2 sets learnable prompts, each with a prompt length of 6. The model is trained for 10 epochs with batch size of 256 and learning rate of $8 \times 10^{-6}$ with a cosine schedule.

\textbf{Few-shot Recognition.} Following the standard few-shot evaluation protocols established in prior works~\cite{rasheed2023fine}, we construct the training set by randomly sampling $K \in \{2, 4, 8, 16\}$ videos per action category across the UCF-101, HMDB-51, and SSv2 datasets. For evaluation, we use the first split of the validation set on UCF-101, HMDB-51, along with the full validation split for SSv2. For this task, we set the context length for both visual and textual prompts to 10, and their prompt depths to 12. The model is trained for 50 epochs with a batch size of 64 and learning rate of $8 \times 10^{-3}$. Other hyper-parameters and settings remain identical to those in the zero-shot experiments.

\textbf{Base-to-Novel Generalization.} In this task, the model is trained on base (seen) classes with each category 16 shots and subsequently evaluated on novel (unseen) categories. We conduct experiments on K400, HMDB-51, UCF-101, and SSv2,  following the base and novel category splits established by ViFi-CLIP~\cite{rasheed2023fine}. Three independent training splits are generated for each dataset and models are trained separately on each of these three splits, and we report the averaged results. The evaluations are consistently performed on the full official validation sets across all datasets. For this task, the model is trained for 11 epochs with a batch size of 64 and a base learning rate of $4 \times 10^{-2}$, while other hyper-parameters are kept identical to the zero-shot experiments.

\section{Prompts and Attributes Details}
\label{sec:attr}
\subsection{Prompts for LLMs}
For the LLMs-Direct setting in Table~\ref{tab:ablation-attributes}, we obtain the attributes by following the approach of ATPrompt~\cite{li2025advancing}, which uses a comprehensive prompt to query LLM to generate dataset-level attributes. Specifically, we query the LLM with the following instruction: ``\texttt{Please give me several general and independent attributes of the categories in \{dataset\}.}'' This strategy produces a universal set of attributes shared across the entire dataset. Additionally, for the Irrelevant setting, we simply provide the model with the most common and uninformative terms across video datasets, namely ``object'' and ``moving''. However, both of these strategies are inherently coarse and fail to capture the fine-grained, class-specific spatial and temporal dynamics, which significantly limits their effectiveness compared to our proposed disentangled Spatial-Temporal design.

To ensure the LLM generates highly relevant and concise attributes, we carefully design our prompt templates. Rather than using generic prompts, we impose strict length constraints and provide explicit semantic context. This strategy is essential to prevent the generated text from exceeding the CLIP 77 token limit and make sure that the generated attributes are of high quality.
For a given action category \texttt{\{cls\}}, the prompts used in our implementation are as follows:
\begin{itemize}
    \item \textit{Spatial Prompt}: ``\texttt{Please provide $N$ concise spatial attributes for the action: \{cls\}. Each attribute should be a short phrase focusing on key objects or scenes}.''
    \item \textit{Temporal Prompt:} ``\texttt{Please decompose the action: \{cls\} into $N$ sequential steps. Each step should be expressed as a brief phrase capturing the core motion}.''
\end{itemize}

\begin{table*}[htbp]
\centering
\caption{Examples of LLM-generated spatial and temporal attributes for representative action categories. Spatial attributes describe key objects, body parts, or scenes, whereas temporal attributes describe the sequential motion process.}
\label{tab:attribute-examples}
\footnotesize
\setlength{\tabcolsep}{3pt}
\renewcommand{\arraystretch}{1.3}
\begin{tabular}{p{2.2cm} p{3.9cm} p{5.9cm}}
\toprule
\textbf{Action Category} & \textbf{Spatial Attributes} & \textbf{Temporal Attributes} \\
\midrule
Brush hair & hairbrush, hair, hand & picking up the hairbrush, holding the hairbrush, brushing the hair \\
Cartwheel & body, arms, legs, hands, feet & raising arms, kicking legs, placing hands on the ground, rotating body, landing on feet \\
Apply eye makeup & eye shadow, eyeliner, mascara, eyeshadow brush, eye & preparing the eye area, applying eye shadow, applying eyeliner, applying mascara \\
Barbequing & grill, charcoal, meat, tongs, marinade, spatula, vegetables & preparing the grill, lighting the charcoal, marinating the meat, cooking the meat and vegetables \\
Bartending & bartender, bar, customers, drinks, shaker, glass, ice & greeting customers, taking orders, mixing drinks, shaking cocktails, pouring drinks \\
\bottomrule
\end{tabular}
\end{table*}

\subsection{Attributes Examples}
Table~\ref{tab:attribute-examples} presents representative examples of the LLM-generated spatial and temporal attributes for several action categories. As demonstrated, the spatial attributes capture salient static visual cues, while the temporal attributes break each action into fine-grained sequential motion steps. This clear semantic decoupling validates the effectiveness of our prompt design and forms a solid foundation for the subsequent multi-modal fusion process.

Importantly, the attribute generation is performed only once as an offline processing step. For each action category, we query the LLM to generate a fixed set of $N$ spatial attributes and $N$ temporal attributes, and the resulting attributes are then stored for subsequent training and evaluation. Therefore, the LLM is not invoked repeatedly during model training or inference. All video samples belonging to the same action category share the same pre-generated attribute set. In our experiments, we set $N=3$, meaning that each action category is associated with three fixed spatial attributes and three fixed temporal attributes throughout all runs. Consequently, the attributes used by the model remain unchanged across repeated training or inference runs, avoiding additional randomness introduced by repeated LLM generation.

\subsection{Ablation Studies on Different LLMs and Prompts}
To further investigate the impact of attribute quality on model performance, we conduct additional analyses by comparing attributes generated by different LLMs and by the same LLM using different prompt templates. 

Inspired by BERTScore~\citep{zhang2019bertscore}, we introduce an \textbf{attribute-set semantic similarity} metric to quantify the semantic consistency between different attribute sets. For each action class, we use a frozen CLIP text encoder to encode the attributes from the two sets into a shared semantic space and compute the pairwise cosine similarity matrix. We then perform bidirectional nearest-neighbor matching between the two attribute sets, where each attribute is matched to its most semantically similar counterpart in the other set. The resulting similarities are aggregated in both directions to obtain a class-level semantic similarity score. Finally, we average the class-level scores across all action classes to derive the dataset-level semantic similarity. The detailed procedure is summarized in Algorithm~\ref{alg:attribute_similarity}.
\begin{algorithm}[ht]
\caption{Attribute-Set Semantic Similarity}
\label{alg:attribute_similarity}
\small
\begin{algorithmic}[1]

\Require 
Attribute sets $\mathcal{A}_c=\{a_i^c\}_{i=1}^{M_c}$ and 
$\mathcal{B}_c=\{b_j^c\}_{j=1}^{N_c}$ for each class 
$c\in\{1,\ldots,C\}$; frozen CLIP text encoder $f_{\mathrm{text}}$

\Ensure 
Dataset-level semantic similarity $S_{\mathrm{dataset}}$

\For{$c=1$ to $C$}

    \State 
    $U_c \gets \operatorname{Normalize}\!\left(f_{\mathrm{text}}(\mathcal{A}_c)\right)$,
    \quad
    $V_c \gets \operatorname{Normalize}\!\left(f_{\mathrm{text}}(\mathcal{B}_c)\right)$

    \State
    $R^c_{ij} \gets \operatorname{CosSim}(\mathbf{u}_i^c,\mathbf{v}_j^c),
    \quad \forall \mathbf{u}_i^c \in U_c,\forall \mathbf{v}_j^c \in V_c$

    \State
    $S_c^{A\rightarrow B}
    \gets
    \frac{1}{M_c}
    \sum_{i=1}^{M_c}
    \max\limits_j R_{ij}^c$

    \State
    $S_c^{B\rightarrow A}
    \gets
    \frac{1}{N_c}
    \sum_{j=1}^{N_c}
    \max\limits_i R_{ij}^c$

    \State
    $S_c
    \gets
    \frac{
    S_c^{A\rightarrow B}
    +
    S_c^{B\rightarrow A}
    }{2}$

\EndFor

\State
$S_{\mathrm{dataset}}
\gets
\frac{1}{C}
\sum_{c=1}^{C} S_c$

\State \Return $S_{\mathrm{dataset}}$

\end{algorithmic}
\end{algorithm}

\begin{table}[ht]
\centering
\small

\caption{Analysis of attributes generated by different LLMs.
(a) Attribute-set semantic similarity between attributes generated by different LLMs and those generated by GPT-5.
(b) Corresponding downstream classification performance averaged across UCF-101 and HMDB-51 datasets under the base-to-novel setting.}
\label{tab:llm_analysis}

\vspace{3pt}

\begin{minipage}[t]{0.58\linewidth}
\vspace{0pt}
\centering
(a) Attribute-set semantic similarity

\vspace{3pt}
\begin{tabular*}{\linewidth}{@{\extracolsep{\fill}}lcccc}
\toprule
 & UCF-101 & HMDB-51 & SSv2 & K-400 \\
\midrule
GPT-5.6 Sol & 0.928 & 0.914 & 0.881 & 0.921 \\
Qwen3.5-9B  & 0.896 & 0.882 & 0.863 & 0.884 \\
Llama 4     & 0.919 & 0.873 & 0.871 & 0.897 \\
\bottomrule
\end{tabular*}
\end{minipage}
\hfill
\begin{minipage}[t]{0.39\linewidth}
\vspace{0pt}
\centering
(b) Downstream performance

\vspace{3pt}
\begin{tabular*}{\linewidth}{@{\extracolsep{\fill}}lccc}
\toprule
 & Base & Novel & HM \\
\midrule
GPT-5 (ours) & 86.3 & 67.0 & 75.4 \\
GPT-5.6 Sol  & 86.4 & 66.8 & 75.3 \\
Qwen3.5-9B   & 85.7 & 66.9 & 75.1 \\
Llama 4      & 86.5 & 66.5 & 75.6 \\
\bottomrule
\end{tabular*}
\end{minipage}

\end{table}

\paragraph{Different LLMs.}
To evaluate the sensitivity of our method with different LLMs, we use GPT-5.6 Sol, Qwen3.5-9B, and Llama 4 Maverick to generate attribute texts. And we use the prompts templates mentioned in Section~\ref{sec:attr}. Taking the GPT-5-generated attribute texts in the paper as the baseline reference, we apply Algorithm\ref{alg:attribute_similarity} to compute the dataset-level semantic similarity between the reference attributes and those generated by each alternative LLM. The evaluation is conducted separately on four video datasets.
Besides, we evaluate downstream classification performance under the base-to-novel setting. We conduct experiments on UCF-101 and HMDB-51 and report the average results across the two datasets. The results are reported in Table~\ref{tab:llm_analysis}.

As shown in Table~\ref{tab:llm_analysis}, attributes generated by different LLMs maintain high semantic consistency with those generated by GPT-5 across all four datasets, with similarity scores ranging from 0.873 to 0.928. Despite minor variations in the generated descriptions, the downstream performance remains highly stable: the average HM varies only from 75.1 to 75.6, compared with 75.4 for GPT-5. Similar trends are observed for both Base and Novel accuracy. These results indicate that the generated attributes are semantically consistent across different LLMs and, more importantly, that such variations have negligible influence on the final recognition performance, demonstrating the robustness of our method to the choice of LLM. This robustness may be attributed to the relatively common and semantically straightforward nature of the action categories considered in our benchmarks, for which generating informative spatial and temporal attributes does not require complex reasoning. As a result, even relatively lightweight LLMs can produce sufficiently reliable attribute descriptions for downstream recognition.

\paragraph{Different Prompts.}
We investigate the impact of different prompts using GPT-5 under the same experimental setting as the original paper. We construct a set of LLM prompts with the same objective: given a specific action category, the LLM is instructed to generate relevant spatial and temporal attribute descriptions. Examples of the LLM prompts are illustrated as follows:

\begin{quote}
\itshape

\textbf{LLM-prompt1:}

\textbf{Spatial:} List $N$ brief spatial attributes for the action \texttt{\{cls\}}, focusing on relevant objects and scenes.

\textbf{Temporal:} Describe the action \texttt{\{cls\}} as $N$ ordered sub-actions using brief phrases.

\vspace{0.8em}

\textbf{LLM-prompt2:}

\textbf{Spatial:} Identify $N$ concise visual cues associated with the action \texttt{\{cls\}}, including key entities, tools, or environments.

\textbf{Temporal:} Break down the action \texttt{\{cls\}} into $N$ sequential motion stages, each expressed as a short phrase.

\end{quote}

We use the prompt in the paper as the baseline and compare it with the other prompts in terms of both dataset-level semantic similarity and base-to-novel classification performance, with the latter averaged over UCF-101 and HMDB-51. The results are reported in Table~\ref{tab:prompt_analysis}.

\begin{table}[ht]
\centering
\small

\caption{Analysis of different LLM prompt templates.
(a) Attribute-set semantic similarity between attributes generated using different prompt templates and those generated using our original prompt.
(b) Corresponding downstream classification performance averaged across UCF-101 and HMDB-51 datasets under the base-to-novel setting.}
\label{tab:prompt_analysis}

\vspace{3pt}

\begin{minipage}[t]{0.56\linewidth}
\vspace{0pt}
\centering
(a) Attribute-set semantic similarity

\vspace{3pt}
\begin{tabular*}{\linewidth}{@{\extracolsep{\fill}}lcccc}
\toprule
 & UCF-101 & HMDB-51 & SSv2 & K-400 \\
\midrule
LLM-prompt1 & 0.921 & 0.932 & 0.902 & 0.938 \\
LLM-prompt2 & 0.916 & 0.904 & 0.915 & 0.921 \\
\bottomrule
\end{tabular*}
\end{minipage}
\hfill
\begin{minipage}[t]{0.41\linewidth}
\vspace{0pt}
\centering
(b) Downstream performance

\vspace{3pt}
\begin{tabular*}{\linewidth}{@{\extracolsep{\fill}}lccc}
\toprule
 & Base & Novel & HM \\
\midrule
Ours        & 86.3 & 67.0 & 75.4 \\
LLM-prompt1 & 86.5 & 66.5 & 75.2 \\
LLM-prompt2 & 86.0 & 67.2 & 75.5 \\
\bottomrule
\end{tabular*}
\end{minipage}

\end{table}

As shown in Table~\ref{tab:prompt_analysis}, the attributes generated using different prompt templates remain highly consistent with those produced by the original prompt, with dataset-level semantic similarity scores ranging from 0.902 to 0.938 across the four datasets. This suggests that the generated spatial and temporal attributes are largely insensitive to moderate variations in prompt formulation. Consistent with this observation, the downstream classification performance also remains stable. The average HM varies only slightly from 75.2 to 75.5, compared with 75.4 using the original prompt, while the Base and Novel accuracies exhibit similarly small fluctuations. These results indicate that our method is robust to prompt formulation and does not rely heavily on a specific prompt template for generating effective attribute guidance.

\section{Additional Experiments}
\label{sec:addition}
\paragraph{Scaling to a Larger Backbone.}
To further examine the scalability of our method, we evaluate it with a larger CLIP ViT-L/14 backbone under the base-to-novel generalization setting on UCF-101. As shown in Table~\ref{tab:overall_comparison}, our method consistently outperforms MSTA~\citep{chen2025efficient}, improving the Base, Novel, and HM performance from 95.6, 76.8, and 85.2 to 96.0, 79.2, and 86.8, respectively. These results demonstrate that the effectiveness of our method is maintained when scaling to a larger visual backbone.

\paragraph{Video-Text Retrieval.}
We further evaluate the generalizability of our method beyond video recognition by conducting experiments on video-text retrieval. Following the evaluation protocol of ViFi-CLIP~\citep{rasheed2023fine}, we evaluate our method on the MSR-VTT 9K split. As shown in Table~\ref{tab:overall_comparison}, our method improves R@1 from 44.8 to 46.2 and R@5 from 72.4 to 76.1 compared with ViFi-CLIP, demonstrating its effectiveness on video-text retrieval tasks.

\begin{table}[ht]
\centering
\small

\caption{Comparison results.}
\label{tab:overall_comparison}

\vspace{3pt}

\begin{minipage}[t]{0.50\linewidth}
\vspace{0pt}
\centering
(a) Base-to-Novel Generalization

\vspace{3pt}
\begin{tabular}{lccc}
\toprule
 & Base & Novel & HM \\
\midrule
MSTA & 95.6 & 76.8 & 85.2 \\
Ours & 96.0 & 79.2 & 86.8 \\
\bottomrule
\end{tabular}
\end{minipage}
\hfill
\begin{minipage}[t]{0.49\linewidth}
\vspace{0pt}
\centering
(b) Video-Text Retrieval

\vspace{3pt}
\begin{tabular}{lcc}
\toprule
 & R@1 & R@5 \\
\midrule
ViFi-CLIP & 44.8 & 72.4 \\
Ours      & 46.2 & 76.1 \\
\bottomrule
\end{tabular}
\end{minipage}

\end{table}

\section{Societal Impacts}
\label{sec:social}
Our work targets video action recognition and may benefit applications such as human--computer interaction, sports analysis, and assistive systems by improving the understanding of fine-grained human actions. At the same time, similar to other video understanding techniques, it may also introduce risks when deployed in real-world scenarios, especially in surveillance-related applications. Recognition errors, dataset bias, or low-quality LLM-generated attributes may lead to unfair performance or inappropriate inferences.

\section{Limitations and Future Work}
\label{sec:limitations}
Currently, ST-AWF relies on text-only large language models (LLMs) to generate semantic attributes for enhancing textual representations, without leveraging visual information during attribute generation. In future work, we plan to explore vision-language models (VLMs) to incorporate visual cues from video content, enabling the generation of more context-aware and visually grounded attributes for improved video understanding. In addition, the current prompting paradigm is constrained by the limited text length of the CLIP text encoder, which restricts the number of attribute words that can be incorporated.
Future work could explore more efficient and flexible prompt paradigm to better utilize richer attribute descriptions under such constraints. Furthermore, although our method is currently designed for video action recognition, extending it to other video understanding tasks, such as video object detection, is a promising direction.

\end{document}